%% file: main.tex
\documentclass[journal]{IEEEtran}
\input{preamble}

\title{R$^2$Loc: Raster-and-Ray Geometry for Feed-Forward UAV-to-Map Localization}
\author{Yibin Ye,  Xichao Teng,  Shuo Chen, Xiaokai Song, Qifeng Yu, Zhang Li\Letter,~\IEEEmembership{Member,~IEEE}
}

\begin{document}
\maketitle
\input{sec/0_abstract}
\input{sec/1_Introduction}

\input{sec/2_related_work}

\input{sec/3_method_revised2}

\input{sec/4_experiments_revised_v6_no_DSM_PnP}

\input{sec/5_conclusion}
\input{sec/7_appendix_revised}
\bibliographystyle{IEEEtran}
\bibliography{main}

\end{document}

%% file: preamble.tex
\usepackage{cite}
\usepackage{amsmath,amssymb}
\usepackage{graphicx}
\usepackage{booktabs,multirow}
\usepackage[dvipsnames]{xcolor}
\usepackage{xspace}
\usepackage{marvosym}
\usepackage{expl3}
\usepackage{xparse}
\usepackage[hyphens]{url}
\usepackage[hidelinks]{hyperref}
\hypersetup{pdftitle={R2Loc: Raster-and-Ray Geometry for Feed-Forward UAV-to-Map Localization}}

\ExplSyntaxOn
\cs_new_eq:NN \RtwoOriginalParagraph \paragraph
\RenewDocumentCommand{\paragraph}{m}
  {
    \tl_set:Nn \l_tmpa_tl {#1}
    \regex_replace_once:nnN { \. \s* \Z } {} \l_tmpa_tl
    \exp_args:NV \RtwoOriginalParagraph \l_tmpa_tl
  }
\ExplSyntaxOff

%% file: sec/0_abstract.tex
% \begin{abstract}
% Absolute visual localization enables UAVs to estimate their global pose under GNSS-dined environments.
% A common setting is to localize an onboard UAV image against a geo-referenced raster map.
% Existing systems typically rely on image retrieval, local feature matching, and geometric pose estimation, which trade off search range, localization precision, and system complexity.
% Feed-forward pose regression offers a simpler alternative, but current models are primarily designed for symmetric perspective-to-perspective settings and do not fully exploit the asymmetric physical geometry of UAV-to-map localization. We present \textbf{R\(^{2}\)Loc}, a \emph{Raster-and-Ray} framework tailored to this asymmetry. R\(^{2}\)Loc encodes reference-map tokens in local metric raster coordinates and UAV-image tokens by camera rays derived from known intrinsics. A lightweight visual-conditioned gate adaptively fuses these complementary geometric cues with visual tokens before cross-view reasoning and pose regression. To improve robustness to uncertain pose priors, we further introduce Pose-Prior Uncertainty-Aware Pair Construction, a training strategy that exposes the model to diverse query--map configurations reflecting variations in coarse pose quality. When jointly trained across heterogeneous datasets, R\(^{2}\)Loc demonstrates accurate localization and zero-shot cross-dataset generalization, remaining effective even in challenging cases with large map-to-UAV footprint ratios and very limited visual overlap.
% \end{abstract}

\begin{abstract}
Absolute visual localization enables UAVs to estimate
their global pose in GNSS-denied environments.
A common setting is to localize an onboard UAV image
against a georeferenced map, such as a digital
orthophoto map (DOM) or satellite map.
Existing approaches typically rely on image retrieval,
feature matching, and geometric pose estimation,
requiring multiple processing stages.
Feed-forward pose regression offers a more direct
alternative, but existing models are primarily
designed for perspective-to-perspective settings
and do not explicitly model the asymmetric geometry
of UAV-to-map localization. We present \textbf{R\(^{2}\)Loc}, a \emph{Raster-and-Ray}
framework tailored to this asymmetry.
R\(^{2}\)Loc encodes reference-map tokens using local
metric raster coordinates and UAV-image tokens
using camera rays derived from known intrinsics.
Lightweight visual-conditioned gates adaptively
integrate these complementary geometric representations
with visual features to directly regress metric
horizontal position and full 3D orientation,
without requiring additional 3D scene geometry
at inference. To improve robustness to uncertain pose priors,
we further introduce Pose-Prior Uncertainty-Aware
Pair Construction, which diversifies training pairs
across candidate-map extents and footprint overlaps. Experiments across six datasets demonstrate
competitive localization accuracy, robustness
to uncertain pose priors, and promising
zero-shot generalization.
In the comparative evaluation, R\(^{2}\)Loc
achieves a 2.7$\times$ inference speedup over
RoMa v2-based localization. Code will be released at
\url{https://github.com/UAV-AVL/R2Loc}.
\end{abstract}


%% file: sec/1_Introduction.tex
\providecommand{\RtwoLoc}{R\(^{2}\)Loc}
\section{Introduction}
\label{sec:introduction}

Absolute visual localization is a key capability for unmanned aerial vehicles (UAVs) operating when Global Navigation Satellite System (GNSS) signals are unavailable or unreliable~\cite{liu2026beyond,Ye_2026_CVPR,dhaouadi2026orthotrack}.
A common setting is to localize an onboard UAV image
against a georeferenced map, such as a digital
orthophoto map (DOM) or satellite map~\cite{UAV-VisLoc,Ye_2026_CVPR,dhaouadi2025ortholoc}. In practice, coarse pose priors from onboard
navigation systems are often used to constrain
the candidate map region \cite{Ye_2026_CVPR}. The accuracy of these priors influences the
choice of localization strategy. When the pose prior is weak, image retrieval
is often used to identify the approximate
location of the UAV image within a large
reference map~\cite{s4g,DenseUAV,he2024leveraging}.
When a tighter prior is available, local
feature matching followed by geometric
estimation can provide more precise localization
~\cite{ye2024coarse,Wu2023uav4l,
wu2026aerialextrematch,ye2026deco}.
Retrieval and matching can also be combined in
coarse-to-fine pipelines~\cite{Ye_2026_CVPR}.
However, such pipelines involve multiple stages
and incur additional computational and system
complexity~\cite{chen2021real,he2024leveraging,
Ye_2026_CVPR}.

Recent feed-forward pose regression and visual geometry models provide a more direct alternative~\cite{chen2024map,dong2025reloc3r,wang2025vggt,yang2025fast3r,wang2026pi3, wang2026vggt}.
By reasoning directly over image tokens, these models can infer camera geometry without explicit feature matching or iterative pose optimization~\cite{dong2025reloc3r,zhang2025flare,wang2025vggt}.
Despite this progress, many general-purpose models
are primarily formulated for relative-pose estimation
or multi-view geometry from perspective images
~\cite{must3r_cvpr25,dong2025reloc3r,
liu2025equipose,wang2025vggt}.
While effective in these settings, they are not
specifically designed for the asymmetric geometry
of UAV-to-map localization.
Specifically, the reference map is a georeferenced
raster product derived from aerial or satellite imagery,
with pixels anchored to a metric map coordinate system,
whereas the UAV query is a perspective image
captured with known camera intrinsics.
These distinct yet complementary geometric properties
are not explicitly modeled by generic perspective-view
formulations~\cite{lin2024relposepp,dust3r_cvpr24,
mast3r_arxiv24,dong2025reloc3r,yang2025fast3r}.
Moreover, relative-pose estimates are typically
expressed in a reference-camera frame rather than
the metric map frame, and may lack metric
translation scale~\cite{Map-free,dong2025reloc3r,wang2025vggt}.

To address these limitations, we introduce \textbf{R\(^{2}\)Loc}, a Raster-and-Ray framework for feed-forward metric UAV-to-map localization.
Building on a shared visual encoder and cross-view
reasoning architecture~\cite{dong2025reloc3r},
\RtwoLoc{} explicitly incorporates the asymmetric
geometry of the reference map and UAV image.
Reference-map tokens are associated with local
metric raster coordinates, while UAV-image tokens
are associated with camera rays derived from
known intrinsics. Lightweight visual-conditioned gates adaptively
fuse geometric encodings with visual features
before cross-view attention.
The resulting representation enables direct
regression of horizontal position and full
3D orientation in the raster-local metric frame,
without a separate scale-recovery stage. Since the geometric encodings are derived from
map georeferencing and camera intrinsics,
\RtwoLoc{} requires no additional 3D scene geometry,
such as digital surface models (DSMs) or 3D city
models, at inference~\cite{LoD-Loc,dhaouadi2025ortholoc,
cheng2026pilot,dhaouadi2026orthotrack}.

To train a more robust model that can cope with uncertain pose priors encountered in real-world deployment, we further introduce \emph{Pose-Prior Uncertainty-Aware Pair Construction}.
In practice, the quality of upstream pose priors
varies across operating conditions, affecting both
the required candidate-map extent and its overlap
with the UAV image footprint
~\cite{Ye_2026_CVPR,dhaouadi2026orthotrack}. 
Larger candidate regions can increase localization
ambiguity, while reduced overlap limits the
shared visual evidence available for localization
~\cite{wu2026aerialextrematch}.
Although existing UAV localization datasets
provide diverse scenes and viewpoints
~\cite{dhaouadi2025ortholoc,Ye_2026_CVPR,
wu2026aerialextrematch},
their native query--map pairs do not
systematically cover varying candidate-map
extents and footprint overlaps. We therefore diversify training pairs across
candidate-map extents and footprint overlaps,
exposing the model to a broader range of
pose-prior uncertainty conditions.

Using this strategy, we train \RtwoLoc{}
jointly on multiple real and synthetic datasets
with DOM and satellite-map references
~\cite{dhaouadi2025ortholoc,Ye_2026_CVPR,
wu2026aerialextrematch}. We evaluate \RtwoLoc{} across six datasets
against matching-based, retrieval-then-matching,
and feed-forward pose and geometry methods. The results demonstrate the effectiveness of
\RtwoLoc{} in accuracy, efficiency, and robustness
to pose-prior uncertainty, together with encouraging
zero-shot transfer to real-world datasets.
Our contributions are summarized as follows:
\begin{itemize}
    \item We introduce \textbf{R\(^{2}\)Loc}, a
feed-forward metric UAV-to-map localization framework
that explicitly models the asymmetric geometry of
reference maps and perspective cameras through
Raster-and-Ray encodings and visual-conditioned fusion.

\item We propose \emph{Pose-Prior Uncertainty-Aware
Pair Construction}, a training strategy that
diversifies query--map pairs across candidate-map
extents and footprint overlaps to improve
robustness to uncertain pose priors.

   \item Extensive experiments validate the accuracy,
efficiency, and robustness of \RtwoLoc{},
including its zero-shot transfer capability.
\end{itemize}

%% file: sec/2_related_work.tex
\section{Related Work}
\subsection{Retrieval- and Matching-Based Localization}

UAV visual localization against georeferenced maps
commonly relies on image retrieval or feature
matching~\cite{couturier2021review,chang2023review,
zhang2025GeoRVLF}.
Retrieval-based methods search georeferenced
map tiles to provide coarse localization over
large areas~\cite{University-1652,DenseUAV,
s4g,ji2024game4loc,UAV-VisLoc}. 
Although effective for large-area localization,
retrieval-based methods often provide only coarse
position estimates based on the retrieved map tiles,
while finer map tiling increases storage and
retrieval costs. When a more accurate pose prior is available, feature matching followed by geometric pose estimation can provide finer localization. Both sparse and dense matching methods have been widely explored~\cite{detone18superpoint,lightglue, LiftFeat, sun2021loftr,DKM,edstedt2024roma, nordstrom2026loma}. 

Recent UAV localization studies have further investigated how viewpoint changes, scale differences, and limited overlap affect feature matching. 
However, reliable matching remains challenging
when weak pose priors require large candidate-map
regions or result in limited overlap with the
UAV image footprint
~\cite{dhaouadi2025ortholoc,
wu2026aerialextrematch,ye2026deco}. To improve localization accuracy and robustness, some methods combine retrieval and matching in coarse-to-fine pipelines ~\cite{chen2021real, he2024leveraging, Ye_2026_CVPR}, while others use temporal information and optical flow to support continuous localization~\cite{dhaouadi2026orthotrack}. 
Unlike retrieval-then-matching pipelines,
\RtwoLoc{} directly regresses
metric poses from UAV images and candidate
reference maps without explicit retrieval
or correspondence matching.

\subsection{Feed-Forward Pose and Geometry Estimation}

Feed-forward pose regression has attracted considerable attention due to its streamlined design and efficient inference. Early absolute pose regression (APR) methods directly predict camera pose from a single image, but typically require scene-specific training or adaptation~\cite{chen2022dfnet, lin2024learning, chen2024map}. 
Relative pose regression (RPR) and map-conditioned
approaches instead estimate poses with respect to
reference images or learned scene representations,
reducing reliance on scene-specific absolute
pose regression~\cite{Map-free,barroso2024mickey,
dong2025reloc3r,zheng2025scene}. More recently, generalist visual geometry models have demonstrated strong capabilities in joint camera pose and scene geometry estimation~\cite{dust3r_cvpr24,mast3r_arxiv24,wang2025vggt,zhang2025flare, wang2026pi3, wang2026vggt}.  Other studies have also incorporated camera
parameters and geometric priors into feed-forward
models to enhance geometric reasoning
~\cite{chen2024map, peng2026omnivggt, chen2026ggpt, wu2026deep}. However, general-purpose relative-pose and
multi-view geometry models are primarily designed
for perspective-image observations, without
explicitly exploiting the distinct geometry of
georeferenced reference maps and calibrated
UAV images. In contrast, \RtwoLoc{} introduces
dedicated metric raster and camera-ray encodings
for feed-forward UAV-to-map localization.

\subsection{Geometry-Aware UAV-to-Map Localization}

Beyond general-purpose pose estimation, recent studies have explored localization methods specifically designed for UAV imagery and georeferenced maps. 
Several approaches exploit 3D scene geometry,
such as LoD city models, surface models, and
georeferenced 3D maps, to establish metric
constraints for UAV pose estimation
~\cite{LoD-Loc,Wu2023uav4l,
cheng2026pilot,deng2026aeromap3d}.
Although effective, such methods often require
additional 3D scene geometry and explicit
geometric optimization. Recent DSM-free geometric approaches investigate
metric localization from 2D orthographic references
without known scene elevations, but still rely on
explicit geometric pose estimation
~\cite{Li2026AH,ye2026ldvp}. 
NGC-GeoLoc regresses dense map coordinates
from UAV imagery, but still relies on
homography estimation and feature-matching
refinement for localization
~\cite{deng2026ngc}. More recently, Bearing-UAV has explored direct
UAV-to-satellite localization using 2D reference
imagery, predicting continuous horizontal position
and heading (3-DoF pose) without additional
3D scene geometry~\cite{liu2026beyond}.
Unlike this 3-DoF approach, \RtwoLoc{} explicitly
models raster-and-ray geometry to directly regress
metric horizontal position and full 3D orientation
(5-DoF pose) from a UAV image and a georeferenced map.

%% file: sec/3_method_revised2.tex
\begin{figure*}[!t]
    \centering
    \includegraphics[width=\textwidth]{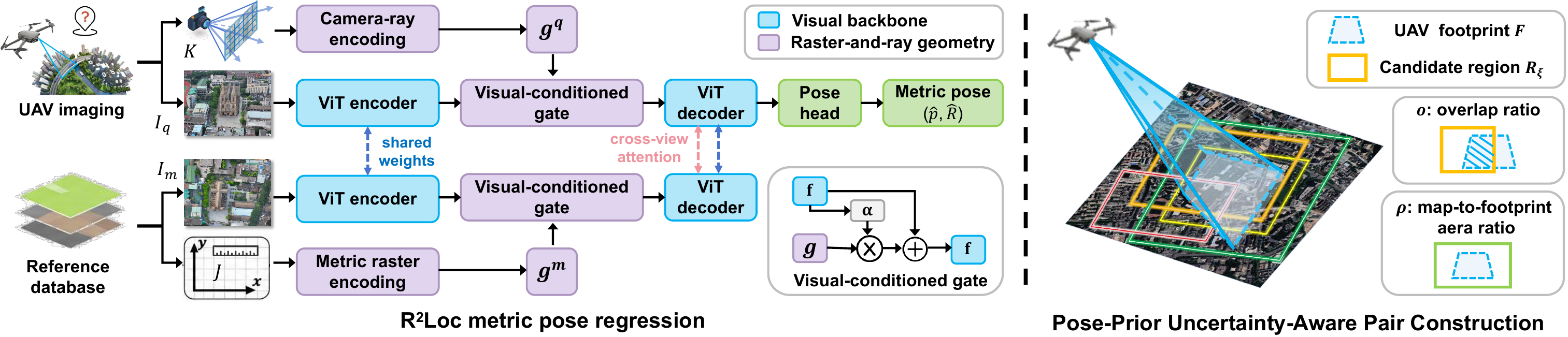}
    \caption{\textbf{Overview of R$^{2}$Loc.}
    \textbf{Left:} Given a georeferenced map
    $I_m$ and a calibrated UAV image $I_q$, R$^{2}$Loc
    incorporates asymmetric Raster-and-Ray geometry
    into a shared visual backbone. Reference-map tokens
    receive local metric raster encodings, while UAV
    tokens receive camera-ray encodings derived from
    known intrinsics. Visual-conditioned gates
    adaptively fuse geometric and visual features
    before cross-view decoding, followed by direct
    5-DoF metric pose regression.
    \textbf{Right:} Pose-Prior Uncertainty-Aware Pair
    Construction varies the extent and alignment
    of candidate reference regions
    $\mathcal R_{\boldsymbol{\xi}}$ relative to the
    UAV footprint $\mathcal F$, producing diverse
    map-to-footprint area ratios $\rho$ and
    footprint overlaps $o$ without perturbing
    the underlying UAV pose.}
    \label{fig:r2loc_overview}
\end{figure*}

\section{Method}
\paragraph{Problem Statement.}
Given a candidate georeferenced map $I_m$
and a UAV query image $I_q$, we denote the
local pixel-to-metric Jacobian of the processed
map by $\mathbf J\in\mathbb R^{2\times2}$ and
the known camera intrinsics by
$\mathbf K\in\mathbb R^{3\times3}$.
R$^{2}$Loc estimates
\begin{equation}
    (\hat{\mathbf p},\hat{\mathbf R})
    =
    f_{\theta}(I_m,I_q;\mathbf J,\mathbf K),
    \label{eq:problem}
\end{equation}
where $\hat{\mathbf p}=[\hat{x},\hat{y}]^\top
\in\mathbb R^2$ is the horizontal UAV position
in the raster-local metric frame, and
$\hat{\mathbf R}\in\mathrm{SO}(3)$ is the
rotation from the raster-local frame to
the camera frame.
We focus on estimating a 5-DoF metric pose
without requiring per-pixel scene elevation
at inference.
The predicted position is transformed to
global coordinates through raster georeferencing.

\paragraph{Method Overview.}
As shown in the left part of Fig.~\ref{fig:r2loc_overview}, R$^{2}$Loc builds on the shared encoder--decoder structure of a two-view transformer~\cite{dust3r_cvpr24, dong2025reloc3r}, while assigning geometry to the two inputs according to their physical roles.
Raster and camera-ray encodings condition the visual tokens through lightweight gates before shared cross-view decoding, after which the UAV representation is used to directly regress a metric pose.
Sec.~\ref{sec:metric_localization} describes the Raster-and-Ray localization network, and Sec.~\ref{sec:pose_prior_pair_construction} presents the training-pair construction strategy for uncertain coarse pose priors.

\subsection{Metric UAV-to-Map Localization}
\label{sec:metric_localization}

\paragraph{Visual Token Encoding.}
Both images are processed by the same visual encoder.
For branch $b\in\{m,q\}$,
\begin{equation}
    \mathbf F^b=\mathcal E(I_b),
    \label{eq:visual_encoding}
\end{equation}
where $\mathbf F^b=[\mathbf f_1^b,\ldots,\mathbf f_N^b]$
denotes the visual tokens projected to the decoder
dimension $D$.
The encoder $\mathcal E$ shares weights across
the two branches, while branch-specific geometry
is introduced before cross-view decoding.

\paragraph{Metric Raster Encoding.}
To expose the physical extent of the reference
map to the network, we encode each reference
token using its raster-local metric coordinates. Let $\mathbf u_j^m=[u_j,v_j]^\top$ denote the pixel center of the $j$-th reference patch in a processed raster of size $(H_m,W_m)$.
Using the metric scale of the two raster axes from $\mathbf J$, its raster-local coordinate is
\begin{equation}
    \mathbf q_j^m
    =
    \begin{bmatrix}
        \lVert\mathbf J_{:,1}\rVert_2\,(u_j-W_m/2)\\
        \lVert\mathbf J_{:,2}\rVert_2\,(v_j-H_m/2)
    \end{bmatrix}
    \in\mathbb R^2.
    \label{eq:map_metric_coord}
\end{equation}
A lightweight learned adapter maps this coordinate to the decoder dimension,
\begin{equation}
    \mathbf g_j^m
    =
    \eta_m\,\phi_m(\mathbf q_j^m)
    \in\mathbb R^D,
    \label{eq:map_geometry}
\end{equation}
where $\phi_m$ is a two-layer MLP and $\eta_m$ is a learned residual scale.
These coordinates express physical distances relative to the
candidate-map center, rather than absolute geographic locations.
They expose the metric extent represented by each input while
allowing the same representation to be used across different scenes.

\paragraph{Camera-Ray Encoding.}
Camera intrinsics are typically available in practical UAV
vision systems, yet some general-purpose models
predict them or operate without requiring known
calibration~\cite{wang2025vggt,dong2025reloc3r}.
Inspired by the camera-aware positional encoding
in MaRePo~\cite{chen2024map}, we explicitly encode each
UAV patch using its intrinsic-normalized camera-ray
coordinates, rather than relying solely on visual
features to infer the viewing geometry.
For the center $(u_j,v_j)$ of the $j$-th UAV patch,
the camera-ray coordinates are computed from the
known intrinsics as
\begin{equation}
    \mathbf q_j^q
    =
    \lambda
    \begin{bmatrix}
        (u_j-c_x)/f_x\\
        (v_j-c_y)/f_y
    \end{bmatrix},
    \label{eq:ray_coord}
\end{equation}
where $(f_x,f_y,c_x,c_y)$ are the intrinsic parameters
of $\mathbf K$, and $\lambda$ is a fixed scaling factor. With $\mathbf q_j^q=[x_j,y_j]^\top$, we encode both
coordinates using fixed sinusoidal functions
and interleave their features at each frequency:
\begin{equation}
\begin{aligned}
\mathbf g_j^q
={}&
\big[
\sin(\omega_k x_j),\cos(\omega_k x_j),\\
&\quad
\sin(\omega_k y_j),\cos(\omega_k y_j)
\big]_{k=0}^{L-1},
\end{aligned}
\label{eq:ray_geometry}
\end{equation}
where $L=D/4$ for decoder dimension $D$, and
$\omega_k=10000^{-k/L}$.
The frequency blocks are concatenated in increasing
order of $k$.
The resulting encoding explicitly represents field-of-view
and off-axis viewing geometry for subsequent cross-view reasoning.

\paragraph{Visual-Conditioned Geometry Fusion.}
The Raster-and-Ray encodings provide complementary
geometric information, but their contributions
may vary across visual tokens.
We therefore use a lightweight visual-conditioned
gate to adaptively modulate the geometric
contribution of each token. For branch $b\in\{m,q\}$, a scalar gate is predicted by
\begin{equation}
    \alpha_j^b
    =
    \sigma\!\left(
        (\mathbf w_b)^\top
        \operatorname{LN}(\mathbf f_j^b)
        +c_b
    \right),
    \qquad
    \alpha_j^b\in(0,1),
    \label{eq:geometry_gate}
\end{equation}
and the decoder input is
\begin{equation}
    \widetilde{\mathbf f}_j^b
    =
    \mathbf f_j^b
    +
    \alpha_j^b\mathbf g_j^b.
    \label{eq:geometry_fusion}
\end{equation}
This scalar residual gate keeps the visual backbone intact while allowing the contribution of geometry to adapt to local visual content.

\paragraph{Cross-View Decoding.}
The geometry-conditioned tokens are passed to the shared cross-view decoder,
\begin{equation}
    (\mathbf H^m,\mathbf H^q)
    =
    \mathcal D
    \left(
        \widetilde{\mathbf F}^m,
        \widetilde{\mathbf F}^q
    \right),
    \label{eq:cross_view_decoder}
\end{equation}
where the two branches share decoder weights and exchange information through cross-attention.

\paragraph{Direct Metric Pose Regression.}
The decoded UAV tokens $\mathbf H^q$ already incorporate information from the reference-map branch.
Because the georeferenced map defines the
localization frame, R$^{2}$Loc predicts only
the UAV pose rather than producing symmetric
relative-pose outputs for both observations
~\cite{dong2025reloc3r}. A lightweight pose head $\psi(\cdot)$ aggregates $\mathbf H^q$ into a global feature $\mathbf h=\psi(\mathbf H^q)$.
Two linear branches predict the horizontal position and an unconstrained 9D rotation representation,
\begin{equation}
    \hat{\mathbf p}=h_p(\mathbf h),
    \qquad
    \mathbf M
    =
    \operatorname{reshape}\!\left(h_R(\mathbf h),3,3\right).
    \label{eq:pose_predictions}
\end{equation}
To obtain a proper rotation, we compute
the singular value decomposition (SVD)
\begin{equation}
\overline{\mathbf M}
=
\operatorname{RowNorm}(\mathbf M)^\top
=
\mathbf U\mathbf\Sigma\mathbf V^\top.
\end{equation}
The final rotation is then given by
\begin{equation}
    \hat{\mathbf R}
    =
    \mathbf V
    \operatorname{diag}
    \!\left(
        1,1,\det(\mathbf V\mathbf U^\top)
    \right)
    \mathbf U^\top,
    \label{eq:svd_rotation}
\end{equation}
which projects the 9D prediction onto $\mathrm{SO}(3)$.

We train R\(^{2}\)Loc by directly supervising metric position and 3D orientation with the weighted objective

\begin{equation}
\mathcal L
=
\lambda_p\mathcal L_p
+
\lambda_R\mathcal L_R,
\label{eq:total_loss}
\end{equation}
where
\begin{equation}
\begin{aligned}
\mathcal L_p
&= \|\hat{\mathbf p}-\mathbf p^*\|_2,\\
\mathcal L_R
&= \arccos\bigl(
\tfrac{\operatorname{tr}(\hat{\mathbf R}^{\top}\mathbf R^*)-1}{2}
\bigr).
\end{aligned}
\label{eq:pose_losses}
\end{equation}
Here, $\operatorname{tr}(\cdot)$ denotes
the matrix trace, and
$(\mathbf p^*,\mathbf R^*)$
denotes the ground-truth pose. 
This direct pose-level objective provides
interpretable position and rotation errors
for both training supervision and performance monitoring.

\subsection{Pose-Prior Uncertainty-Aware Pair Construction}
\label{sec:pose_prior_pair_construction}
Uncertainty in coarse pose priors can manifest as
varying candidate-map extents and footprint overlaps.
To improve robustness to such uncertainty,
we construct training pairs by adjusting the extent
and alignment of the candidate reference region
without perturbing the physical UAV pose,
as illustrated in the right part of
Fig.~\ref{fig:r2loc_overview}.
Each query--map pair is characterized by
$\boldsymbol{\xi}=(\rho,o)$, where $\rho$ denotes
the map-to-footprint area ratio and $o$ denotes
the footprint overlap.
These two quantities serve as proxies for
pose-prior uncertainty.
For a fixed query image and its camera
intrinsics, given
$\mathbf x=(I_m,I_q,\mathbf J,\mathbf K,
\mathbf p^*,\mathbf R^*)$,
the map-side pair-construction operator is
defined as
\begin{equation}
\begin{aligned}
\mathbf x^{\boldsymbol{\xi}}
=
\mathcal C_{\boldsymbol{\xi}}(\mathbf x)
=
(&I_m^{\boldsymbol{\xi}},
I_q,
\mathbf J^{\boldsymbol{\xi}},
\mathbf K,
\mathbf p_{\boldsymbol{\xi}}^*,
\mathbf R^*).
\end{aligned}
\label{eq:pair_construction}
\end{equation}
The construction modifies the candidate map and
its associated metric coordinates while preserving
the physical camera pose.

\paragraph{Candidate Extent and Alignment.}
During offline pair construction, we approximate the
ground footprint of the UAV image using camera geometry.
Specifically, we intersect the image boundary rays with
the reference plane $z=z_0$.
For a boundary pixel
$\tilde{\mathbf u}=[u,v,1]^\top$,
the intersection is
\begin{equation}
\mathbf X(\mathbf u)
=
\mathbf C^*
+
\frac{z_0-C_z^*}
{\mathbf e_3^\top\mathbf R^{*\top}
\mathbf K^{-1}\tilde{\mathbf u}}
\mathbf R^{*\top}\mathbf K^{-1}
\tilde{\mathbf u},
\label{eq:footprint_projection}
\end{equation}
where $\mathbf C^*$ is the ground-truth
camera center, $C_z^*$ is its vertical
coordinate, and $\mathbf e_3=[0,0,1]^\top$.
When all four corner rays intersect the reference
plane in front of the camera with sufficient
depression angles, their intersections define
the approximate ground footprint.
For near-horizontal views, we use an
affine approximation as a fallback.
The resulting footprint is denoted by $\mathcal F$.
We then construct a candidate reference region
$\mathcal R_{\boldsymbol{\xi}}$ and characterize
its spatial relation to the footprint by
\begin{equation}
\rho
=
\frac{
\operatorname{Area}(\mathcal R_{\boldsymbol{\xi}})
}{
\operatorname{Area}(\mathcal F)
},
\label{eq:area_ratio}
\end{equation}
and
\begin{equation}
o
=
\frac{
\operatorname{Area}
\left(
\mathcal R_{\boldsymbol{\xi}}
\cap
\mathcal F
\right)
}{
\operatorname{Area}(\mathcal F)
}.
\label{eq:overlap_ratio}
\end{equation}
Here, $\rho$ measures the candidate-map extent
relative to the UAV footprint, while $o$ measures
the fraction of the footprint covered by the
candidate region. We vary the size of
$\mathcal R_{\boldsymbol{\xi}}$ to control $\rho$
and shift its center to obtain different overlap
levels $o$.

To further diversify the resulting $(\rho,o)$
distribution, we additionally vary the effective
query observation support through an
aspect-preserving centered crop with scale $s$:
\begin{equation}
I_q^{(s)}
=
\mathcal C_s(I_q),
\qquad
\mathbf K^{(s)}
=
\mathbf A_q(s)\mathbf K,
\label{eq:query_support}
\end{equation}
where $\mathbf A_q(s)$ is the corresponding
image-coordinate transform.
The cropped query defines an updated footprint
$\mathcal F_s$, which is used to compute
$\rho$ and $o$ when cropping is applied.
After selecting the candidate region, we update
its $\mathbf J^{\boldsymbol{\xi}}$ and $\mathbf p_{\boldsymbol{\xi}}^*$
accordingly.  Together, these operations train the model to
localize under varying pose-prior uncertainty.

%% file: sec/4_experiments_revised_v6_no_DSM_PnP.tex
\section{Experiments}
\label{sec:r2exp}
\subsection{Experimental Setup}
\label{sec:r2exp_setup}
\label{sec:experimental_setup}

\paragraph{Datasets and Splits.}
We jointly train  \RtwoLoc{} on three heterogeneous UAV localization
datasets~\cite{Ye_2026_CVPR,dhaouadi2025ortholoc,wu2026aerialextrematch}, covering different reference modalities, viewpoints, and localization
conditions. \textbf{AnyVisLoc}~\cite{Ye_2026_CVPR} comprises real UAV images
from 24 scenes, with both DOM and satellite-map references.
As no official split is provided, we use a fixed scene-disjoint
16/4/4 train/validation/test partition. Both reference modalities
follow the same partition but are evaluated separately.
\textbf{OrthoLoC}~\cite{dhaouadi2025ortholoc} provides UAV images
paired with DOM references. We follow the official data splits,
reporting \textit{inPlace} (previously observed locations) and
\textit{outPlace} (held-out locations) independently. \textbf{AerialExtreMatch}~\cite{wu2026aerialextrematch} provides
synthetic oblique UAV images, near-nadir reference views, depth,
and camera geometry. 
Since the released training data and evaluation benchmark
may contain overlapping source regions, we adopt a
scene-disjoint 43/9/10 train/validation/test split.
As the original reference views are not orthorectified,
we reproject them into metric DOMs using reference-view
depth and camera geometry, while retaining the paired
UAV images. We refer to this orthorectified dataset as AEM-Ortho
in the following experiments. Notably, except for OrthoLoC \textit{inPlace}, which shares
geographic regions with the training set but uses
distinct UAV images, all test sets contain entirely
unseen scenes, with both UAV images and reference
maps excluded from training.  Ground-truth camera geometry is used for
offline pair construction and evaluation,
but is not required by \RtwoLoc{} at inference. Further dataset preparation details are provided
in Appendix~\ref{sec:supp_data}.

\paragraph{Training Details and Evaluation Metrics.}
\RtwoLoc{} is initialized from a pretrained two-view
backbone~\cite{dong2025reloc3r}.
The visual encoder is frozen, while the decoder
and newly introduced modules are optimized.
Both UAV and reference images are resized to
\(512\times384\).
Training is performed for 250 epochs on four NVIDIA
RTX 4090 GPUs using AdamW, with a batch size of four
per GPU and a weight decay of \(0.01\).
The learning rates are set to \(2\times10^{-5}\)
for trainable pretrained parameters and
\(1\times10^{-4}\) for newly introduced parameters,
with cosine decay to \(1\times10^{-6}\).
The loss weights are set to \(\lambda_p=1\)
and \(\lambda_R=20\).
The three training datasets are sampled with equal
probability. For training pair construction, candidate-map sampling on AnyVisLoc and OrthoLoC targets
$\rho\in[1,16]$ and $o\in[0.1,1]$, while AEM-Ortho retains its fixed reference maps. The query crop scale $s$ is sampled from $[0.4,1]$. The checkpoint with the lowest validation loss
is used for all comparative, robustness, and zero-shot
evaluations. Separate models are trained only for ablation studies.

Horizontal position error (XY, in meters) and
\(\mathrm{SO}(3)\) rotation error (in degrees)
are reported, together with joint pose Recall
at 3\,m/3$^\circ$, 5\,m/5$^\circ$,
and 10\,m/10$^\circ$.
A prediction is counted as successful only when
both position and rotation errors fall within
their respective thresholds.
Failed estimates are included in Recall denominators
and assigned infinite errors.
Unsupported metrics are marked as --. Inference time is measured using a single NVIDIA RTX 4090 GPU
and an Intel Xeon Platinum 8370C CPU (2.80\,GHz).
All method-specific online processing stages are included.
Model loading and disk I/O are excluded.

\paragraph{Compared Methods.}
We compare \RtwoLoc{} against three categories of methods:
matching-based approaches, retrieval-then-matching pipelines,
and feed-forward pose and geometry estimation models.

\textbf{Matching-based approaches.}
We evaluate RoMa v2~\cite{edstedt2026roma},
RoMa~\cite{edstedt2024roma},
UFM~\cite{zhang2025ufm},
LoMa~\cite{nordstrom2026loma}, and
SuperPoint+LightGlue (SP+LG)~\cite{detone18superpoint,lightglue}.
All matching models use their base configurations
with publicly released pretrained weights.
Since \RtwoLoc{} does not require explicit 3D scene
geometry, camera poses are estimated for all matching
pipelines using RANSAC-based PnP under a planar
scene assumption~\cite{ye2026deco},
without additional elevation information (Planar-PnP).

\textbf{Retrieval-then-matching pipelines.} Image retrieval identifies a reference region but does not directly
recover a continuous metric camera pose. 
Following the coarse-to-fine localization strategy
in~\cite{Ye_2026_CVPR}, we combine image retrieval
with matching-based pose estimation.
We evaluate Sample4Geo~\cite{s4g}, CAMP~\cite{wu2024camp},
DAC~\cite{DAC}, and MEAN~\cite{MEAN}.
For each retriever, a gallery of tiles is constructed
within the candidate map.
The tiles are axis-aligned 4:3 rectangles with an area approximately equal to the UAV footprint, using half-tile strides
in both dimensions. The footprint scale is derived from ground-truth geometry,
providing the retrieval pipelines with an oracle scale prior
for scale-consistent retrieval~\cite{ye2026scale}, whereas \RtwoLoc{} requires
no such prior at inference. If the tile dimensions exceed those of the candidate map,
the full candidate map is used instead. Each retriever selects the top-ranked tile from the gallery.
The selected tile is then matched to the UAV query using
RoMa v2, followed by camera pose estimation with Planar-PnP.
The final location is taken as the estimated camera center
rather than the retrieved tile center.
Both publicly available pretrained weights and models
fine-tuned on the same training data used to train
\RtwoLoc{} are evaluated.

\textbf{Feed-forward pose and geometry models.}
We evaluate the relative-pose model
reloc3r~\cite{dong2025reloc3r},
the general-purpose visual geometry models
VGGT~\cite{wang2025vggt} and
VGGT-$\Omega$~\cite{wang2026vggt},
and the UAV-specific localization model
Bearing-UAV~\cite{liu2026beyond}.
Since reloc3r predicts relative rotation and
a scale-ambiguous translation direction,
only its rotation is evaluated after conversion
to the common map coordinate frame.
Bearing-UAV is evaluated on position only,
using both its publicly available pretrained
weights and weights fine-tuned on the source
training data.
For VGGT and VGGT-$\Omega$, the predicted geometry
is subject to scale and coordinate-frame ambiguities.
We therefore align the predicted reference geometry
to the georeferenced reference plane and apply
the resulting similarity transformation to the
predicted query pose.
Neither the ground-truth query pose nor its depth
is used for alignment. Further details on baseline adaptation are provided
in Appendix~\ref{sec:supp_baselines}.

\begin{table*}[!t]
\centering
\caption{Localization results on OrthoLoC and AEM-Ortho. Median XY/SO(3) errors and joint Recall include all pairs; failures have infinite error, and unsupported metrics are marked --. $\dagger$ denotes inference time including PnP-based pose estimation. FT denotes source-data fine-tuning. Bold/underline denote the best/second
distinct displayed values.}
\label{tab:r2_main}
\label{tab:r2_main_ortho_aem}
\label{tab:r2_main_aem}
\begingroup\setlength{\tabcolsep}{1.65pt}\renewcommand{\arraystretch}{1.10}\scriptsize
\resizebox{\textwidth}{!}{%
\begin{tabular}{@{}lrrrrrrrrrrrrrrrr@{}}
\toprule
 & \multicolumn{5}{c}{\textbf{OrthoLoC inPlace}} & \multicolumn{5}{c}{\textbf{OrthoLoC outPlace}} & \multicolumn{5}{c}{\textbf{AEM-Ortho}} & \multirow{3}{*}{\shortstack{Time (ms)\\Median $\downarrow$}} \\
\cmidrule(lr){2-6}\cmidrule(lr){7-11}\cmidrule(lr){12-16}
 & \multicolumn{2}{c}{Median $\downarrow$} & \multicolumn{3}{c}{Recall (\%) $\uparrow$} & \multicolumn{2}{c}{Median $\downarrow$} & \multicolumn{3}{c}{Recall (\%) $\uparrow$} & \multicolumn{2}{c}{Median $\downarrow$} & \multicolumn{3}{c}{Recall (\%) $\uparrow$} & \\
Method & XY (m) & SO(3) ($^\circ$) & 3\,m/3$^\circ$ & 5\,m/5$^\circ$ & 10\,m/10$^\circ$ & XY (m) & SO(3) ($^\circ$) & 3\,m/3$^\circ$ & 5\,m/5$^\circ$ & 10\,m/10$^\circ$ & XY (m) & SO(3) ($^\circ$) & 3\,m/3$^\circ$ & 5\,m/5$^\circ$ & 10\,m/10$^\circ$ & \\
\midrule
\multicolumn{17}{@{}l}{\textit{Matching-based methods}} \\
RoMa v2~\cite{edstedt2026roma} & 2.51 & 1.46 & 58.0 & 77.8 & \underline{97.2} & \textbf{1.48} & \textbf{0.81} & \textbf{65.0} & \underline{71.2} & \underline{80.0} & \underline{5.11} & \underline{2.13} & \underline{29.8} & \underline{49.0} & \underline{72.1} & 126$^{\dagger}$ \\
RoMa~\cite{edstedt2024roma} & 5.16 & 2.89 & 33.0 & 48.9 & 67.6 & 4.63 & 2.68 & 45.2 & 50.8 & 58.2 & 6.09 & 2.53 & 28.1 & 44.1 & 60.8 & 344$^{\dagger}$ \\
UFM~\cite{zhang2025ufm} & 2.61 & 1.64 & 56.8 & 73.3 & 90.3 & 5.11 & 2.67 & 43.3 & 50.0 & 55.6 & 8.62 & 3.04 & 19.7 & 33.7 & 53.6 & 131$^{\dagger}$ \\
LoMa~\cite{nordstrom2026loma} & 2.78 & 1.56 & 53.4 & 72.2 & 96.6 & 2.80 & 1.53 & 51.8 & 64.9 & 78.9 & 8.77 & 3.36 & 20.2 & 34.2 & 53.0 & 217$^{\dagger}$ \\
SP+LG~\cite{detone18superpoint,lightglue} & 247.42 & 177.94 & 10.8 & 17.0 & 22.7 & $\infty$ & $\infty$ & 17.5 & 21.3 & 24.2 & 407.39 & 72.65 & 11.6 & 19.3 & 29.6 & 62$^{\dagger}$ \\
\midrule
\multicolumn{17}{@{}l}{\textit{Retrieval-then-matching methods}} \\
Sample4Geo~\cite{s4g} $\to$ RoMa v2 & 2.70 & 1.48 & 56.2 & 80.1 & 94.3 & 1.88 & 1.07 & 60.4 & 67.3 & 75.5 & 6.21 & 2.46 & 26.1 & 42.5 & 62.9 & 197$^{\dagger}$ \\
Sample4Geo~\cite{s4g} (FT) $\to$ RoMa v2 & 2.57 & 1.43 & 58.0 & 78.4 & 96.6 & 1.87 & \underline{1.04} & \underline{62.4} & 68.6 & 76.9 & 5.58 & 2.26 & 28.2 & 46.0 & 67.5 & 197$^{\dagger}$ \\
CAMP~\cite{wu2024camp} $\to$ RoMa v2 & \underline{2.47} & \underline{1.34} & \underline{58.5} & \underline{81.2} & 94.9 & 1.98 & 1.11 & 59.6 & 66.1 & 75.3 & 6.11 & 2.43 & 26.5 & 43.0 & 63.6 & 198$^{\dagger}$ \\
CAMP~\cite{wu2024camp} (FT) $\to$ RoMa v2 & 2.63 & 1.44 & 56.2 & 79.0 & 94.3 & 1.86 & \underline{1.04} & 61.7 & 68.1 & 76.5 & 5.65 & 2.28 & 27.9 & 45.4 & 66.7 & 198$^{\dagger}$ \\
DAC~\cite{DAC} $\to$ RoMa v2 & 2.65 & 1.48 & 56.2 & 80.1 & 95.5 & 1.94 & 1.08 & 60.8 & 68.1 & 75.6 & 6.21 & 2.46 & 26.1 & 42.6 & 63.0 & 203$^{\dagger}$ \\
DAC~\cite{DAC} (FT) $\to$ RoMa v2 & 2.89 & 1.65 & 51.7 & 75.0 & 93.8 & 1.88 & 1.06 & 61.8 & 68.1 & 76.2 & 5.62 & 2.28 & 28.1 & 45.7 & 67.0 & 203$^{\dagger}$ \\
MEAN~\cite{MEAN} $\to$ RoMa v2 & \underline{2.47} & 1.44 & 56.8 & 79.0 & 94.9 & 2.00 & 1.15 & 59.3 & 66.3 & 74.6 & 6.25 & 2.47 & 25.9 & 42.3 & 62.7 & 184$^{\dagger}$ \\
MEAN~\cite{MEAN} (FT) $\to$ RoMa v2 & 2.76 & 1.49 & 55.7 & 77.8 & 95.5 & \underline{1.84} & \underline{1.04} & 61.4 & 68.0 & 75.3 & 5.64 & 2.28 & 27.9 & 45.5 & 66.9 & 184$^{\dagger}$ \\
\midrule
\multicolumn{17}{@{}l}{\textit{Feed-forward pose and geometry models}} \\
reloc3r~\cite{dong2025reloc3r} & -- & 7.16 & -- & -- & -- & -- & 9.07 & -- & -- & -- & -- & 12.55 & -- & -- & -- & \underline{38} \\
Bearing-UAV~\cite{liu2026beyond} & 48.78 & -- & -- & -- & -- & 46.79 & -- & -- & -- & -- & 285.07 & -- & -- & -- & -- & \textbf{17} \\
Bearing-UAV~\cite{liu2026beyond} (FT) & 37.35 & -- & -- & -- & -- & 46.87 & -- & -- & -- & -- & 143.98 & -- & -- & -- & -- & \textbf{17} \\
VGGT~\cite{wang2025vggt} & 19.20 & 8.25 & 1.1 & 5.1 & 30.1 & 214.85 & 19.86 & 0.6 & 3.8 & 14.1 & 50.00 & 5.03 & 1.0 & 3.1 & 9.6 & 144 \\
VGGT-$\Omega$~\cite{wang2026vggt} & 33.88 & 11.92 & 0.6 & 1.1 & 9.1 & 47.78 & 16.67 & 0.0 & 0.4 & 3.0 & 16.63 & 2.28 & 4.3 & 11.5 & 30.9 & 80 \\
\midrule
\multicolumn{17}{@{}l}{\textit{Our method}} \\
\RtwoLoc{} (Ours) & \textbf{1.15} & \textbf{0.82} & \textbf{96.0} & \textbf{100.0} & \textbf{100.0} & 2.85 & 1.34 & 48.3 & \textbf{75.4} & \textbf{88.8} & \textbf{4.32} & \textbf{1.03} & \textbf{35.0} & \textbf{54.8} & \textbf{77.7} & 47 \\
\bottomrule
\end{tabular}}
\endgroup
\end{table*}

\begin{figure*}[!t]
\centering
\includegraphics[width=\textwidth]{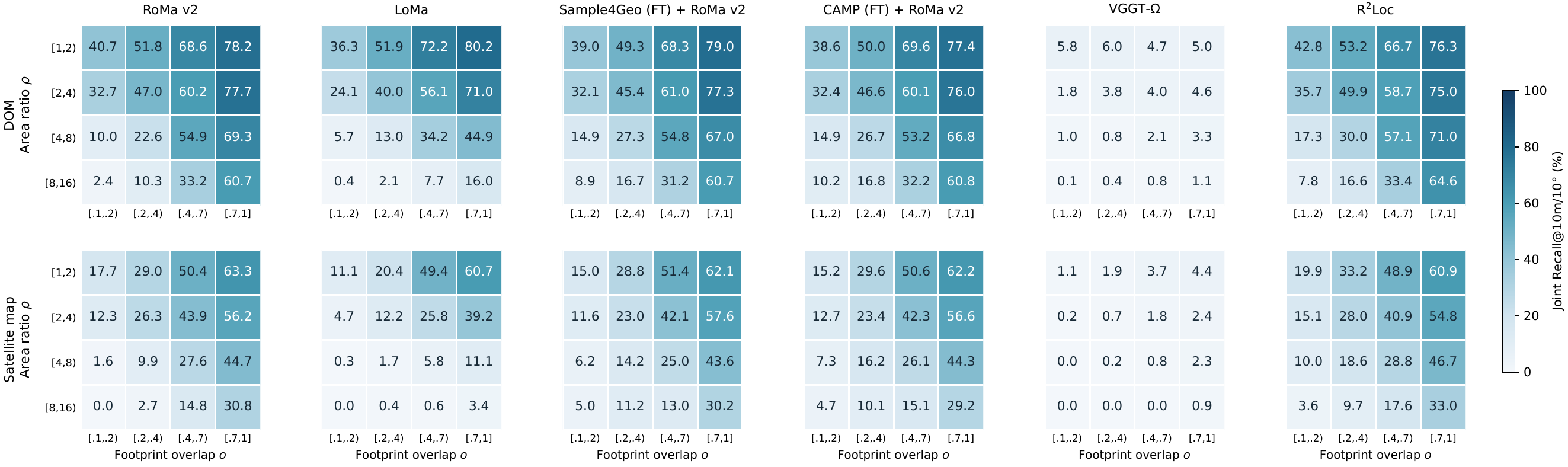}
\caption{Robustness to pose-prior uncertainty on AnyVisLoc.
Joint Recall@10\,m/10$^\circ$ (\%) on the shared pairs described
in the text. Rows within each panel increase $\rho$; columns
increase $o$. The common color scale spans $[0,100]$.
FT denotes source-data fine-tuning.}
\label{fig:r2_uncertainty}
\end{figure*}

\subsection{Comparative Evaluation}
\label{sec:r2exp_comparison}
We evaluate \RtwoLoc{} across four complementary settings.
First, OrthoLoC and AEM-Ortho provide fixed reference maps
for comparing localization  accuracy and inference time.
Second, the larger AnyVisLoc maps allow us to vary
candidate-map extent and footprint overlap to assess
localization performance under different levels of
pose-prior uncertainty.
Third, zero-shot generalization is evaluated on three
additional UAV visual localization datasets without
target-dataset fine-tuning.
Finally, qualitative comparisons illustrate successful
and failed localization cases,
while cross-view association visualizations
provide insight into the model's predictions.

\paragraph{Localization Accuracy and Efficiency.}
\label{sec:r2exp_accuracy}
\label{sec:main_results}

As shown in Table~\ref{tab:r2_main},
\RtwoLoc{} achieves the lowest median position
and rotation errors and the highest joint Recall
at all thresholds on OrthoLoC \textit{inPlace}
and AEM-Ortho.
On OrthoLoC \textit{outPlace}, RoMa v2 achieves
lower median pose errors and higher Recall
at the strictest 3\,m/3$^\circ$ threshold
(65.0\% versus 48.3\%).
However, \RtwoLoc{} achieves higher Recall
at 5\,m/5$^\circ$ and 10\,m/10$^\circ$,
reaching 88.8\% at the latter threshold
compared with 80.0\% for RoMa v2.
These results highlight the competitive localization
accuracy of \RtwoLoc{} and its ability to successfully
localize more queries at moderate error tolerances. Compared with direct RoMa v2 matching,
retrieval-then-matching pipelines improve some
Recall metrics over direct matching on OrthoLoC
\textit{inPlace}, but provide less consistent
benefits on \textit{outPlace} and AEM-Ortho.
Fine-tuning the retrieval models generally
improves performance on \textit{outPlace}
and AEM-Ortho, while its benefits on
\textit{inPlace} are less consistent.
The limited gains from retrieval may be partly
attributed to the relatively small candidate maps
and substantial footprint overlap in these settings.
Under such conditions, direct matching can often
establish sufficient correspondences for pose
estimation, whereas retrieval introduces an
additional stage with potential error propagation.

The general-purpose feed-forward models reloc3r, VGGT,
and VGGT-$\Omega$ perform substantially worse
than the stronger localization methods.
This may be because they are not specifically
designed or trained for UAV-to-map localization.
Bearing-UAV also exhibits large position errors,
even after fine-tuning.
Although it achieves promising results on the
near-nadir UAV imagery evaluated in its original work,
its limited performance on our datasets suggests
that it may be less effective for oblique UAV views. In terms of efficiency, \RtwoLoc{} achieves a 2.7$\times$ inference speedup over RoMa v2
and a 3.9--4.3$\times$ speedup over the
retrieval-then-matching pipelines.
Its feed-forward prediction directly estimates
metric position and orientation without
explicit feature matching or iterative pose solving.
Overall, \RtwoLoc{} achieves strong localization
accuracy with high computational efficiency.

\begin{table*}[!t]
\centering
\caption{Zero-shot localization on AirZoo-Real, GeoRVLF, and UAVD4L. Methods with source-data fine-tuning use their FT checkpoints. Metrics and failure handling follow Table~\ref{tab:r2_main}; Recall pools all realized pairs. Bold/underline denote the best/second
distinct displayed values.}
\label{tab:r2_zeroshot}
\label{tab:r2_zeroshot_uavd4l}
\begingroup\setlength{\tabcolsep}{1.65pt}\renewcommand{\arraystretch}{1.10}\scriptsize
\resizebox{\textwidth}{!}{%
\begin{tabular}{@{}lrrrrrrrrrrrrrrr@{}}
\toprule
 & \multicolumn{5}{c}{\textbf{AirZoo-Real}} & \multicolumn{5}{c}{\textbf{GeoRVLF}} & \multicolumn{5}{c}{\textbf{UAVD4L}} \\
\cmidrule(lr){2-6}\cmidrule(lr){7-11}\cmidrule(lr){12-16}
 & \multicolumn{2}{c}{Median $\downarrow$} & \multicolumn{3}{c}{Recall (\%) $\uparrow$} & \multicolumn{2}{c}{Median $\downarrow$} & \multicolumn{3}{c}{Recall (\%) $\uparrow$} & \multicolumn{2}{c}{Median $\downarrow$} & \multicolumn{3}{c}{Recall (\%) $\uparrow$} \\
Method & XY (m) & SO(3) ($^\circ$) & 3\,m/3$^\circ$ & 5\,m/5$^\circ$ & 10\,m/10$^\circ$ & XY (m) & SO(3) ($^\circ$) & 3\,m/3$^\circ$ & 5\,m/5$^\circ$ & 10\,m/10$^\circ$ & XY (m) & SO(3) ($^\circ$) & 3\,m/3$^\circ$ & 5\,m/5$^\circ$ & 10\,m/10$^\circ$ \\
\midrule
\multicolumn{16}{@{}l}{\textit{Matching-based methods}} \\
RoMa v2~\cite{edstedt2026roma} & 232.84 & 102.23 & \textbf{3.0} & \underline{7.8} & \underline{14.9} & \underline{109.84} & \underline{70.91} & 0.1 & 1.0 & 6.2 & \textbf{9.01} & \textbf{4.59} & \textbf{18.2} & \textbf{32.2} & \textbf{52.1} \\
RoMa~\cite{edstedt2024roma} & 1274.29 & 137.34 & 1.4 & 3.1 & 5.8 & 277.90 & 108.56 & 0.1 & 0.9 & \underline{7.2} & 844.91 & 128.34 & 5.1 & 8.6 & 13.5 \\
UFM~\cite{zhang2025ufm} & $\infty$ & $\infty$ & 0.1 & 0.2 & 0.6 & $\infty$ & $\infty$ & 0.0 & 0.1 & 1.4 & $\infty$ & $\infty$ & 5.3 & 10.2 & 17.1 \\
LoMa~\cite{nordstrom2026loma} & $\infty$ & $\infty$ & 0.7 & 1.8 & 4.2 & 333.99 & 140.12 & 0.0 & 1.1 & 6.0 & 593.25 & 139.16 & 6.7 & 13.7 & 24.4 \\
SP+LG~\cite{detone18superpoint,lightglue} & $\infty$ & $\infty$ & 0.3 & 0.6 & 1.6 & $\infty$ & $\infty$ & 0.0 & 0.0 & 0.9 & $\infty$ & $\infty$ & 0.5 & 1.3 & 3.2 \\
\midrule
\multicolumn{16}{@{}l}{\textit{Retrieval-then-matching methods}} \\
Sample4Geo~\cite{s4g} (FT) $\to$ RoMa v2 & 254.77 & 118.27 & 2.2 & 6.1 & 12.8 & 120.23 & 85.45 & \underline{0.2} & 1.1 & 5.6 & \underline{11.28} & \underline{5.54} & 16.2 & \underline{30.0} & \underline{47.9} \\
CAMP~\cite{wu2024camp} (FT) $\to$ RoMa v2 & 247.80 & 117.64 & \underline{2.5} & 6.2 & 12.9 & 124.78 & 90.38 & 0.1 & 1.0 & 5.6 & 11.71 & 5.69 & 16.5 & 29.6 & 47.4 \\
DAC~\cite{DAC} (FT) $\to$ RoMa v2 & 245.69 & 118.89 & 2.2 & 6.0 & 12.7 & 123.84 & 89.63 & \underline{0.2} & 0.9 & 5.8 & 13.28 & 6.19 & \underline{17.0} & 29.2 & 45.4 \\
MEAN~\cite{MEAN} (FT) $\to$ RoMa v2 & 251.80 & 118.25 & 2.4 & 6.0 & 12.4 & 120.20 & 86.43 & \underline{0.2} & \underline{1.4} & 6.2 & 12.24 & 5.91 & 16.5 & 29.4 & 46.6 \\
\midrule
\multicolumn{16}{@{}l}{\textit{Feed-forward pose and geometry models}} \\
reloc3r~\cite{dong2025reloc3r} & -- & 86.08 & -- & -- & -- & -- & 90.37 & -- & -- & -- & -- & 41.30 & -- & -- & -- \\
Bearing-UAV~\cite{liu2026beyond} (FT) & \underline{230.12} & -- & -- & -- & -- & 130.61 & -- & -- & -- & -- & 215.93 & -- & -- & -- & -- \\
VGGT~\cite{wang2025vggt} & 354.66 & 57.26 & 0.0 & 0.0 & 0.1 & 408.65 & 117.74 & 0.0 & 0.0 & 0.0 & 376.52 & 15.80 & 0.1 & 0.5 & 3.0 \\
VGGT-$\Omega$~\cite{wang2026vggt} & 292.13 & \underline{34.63} & 0.0 & 0.3 & 1.5 & 466.86 & 122.37 & 0.0 & 0.0 & 0.0 & 214.12 & 12.95 & 0.1 & 0.8 & 5.4 \\
\midrule
\multicolumn{16}{@{}l}{\textit{Our method}} \\
\RtwoLoc{} (Ours) & \textbf{38.15} & \textbf{11.51} & 2.1 & \textbf{7.9} & \textbf{22.9} & \textbf{17.01} & \textbf{66.06} & \textbf{1.5} & \textbf{4.7} & \textbf{12.7} & 12.38 & 5.70 & 4.8 & 17.3 & 40.9 \\
\bottomrule
\end{tabular}}
\endgroup
\end{table*}

\begin{figure*}[t]
\centering
\includegraphics[width=\textwidth]{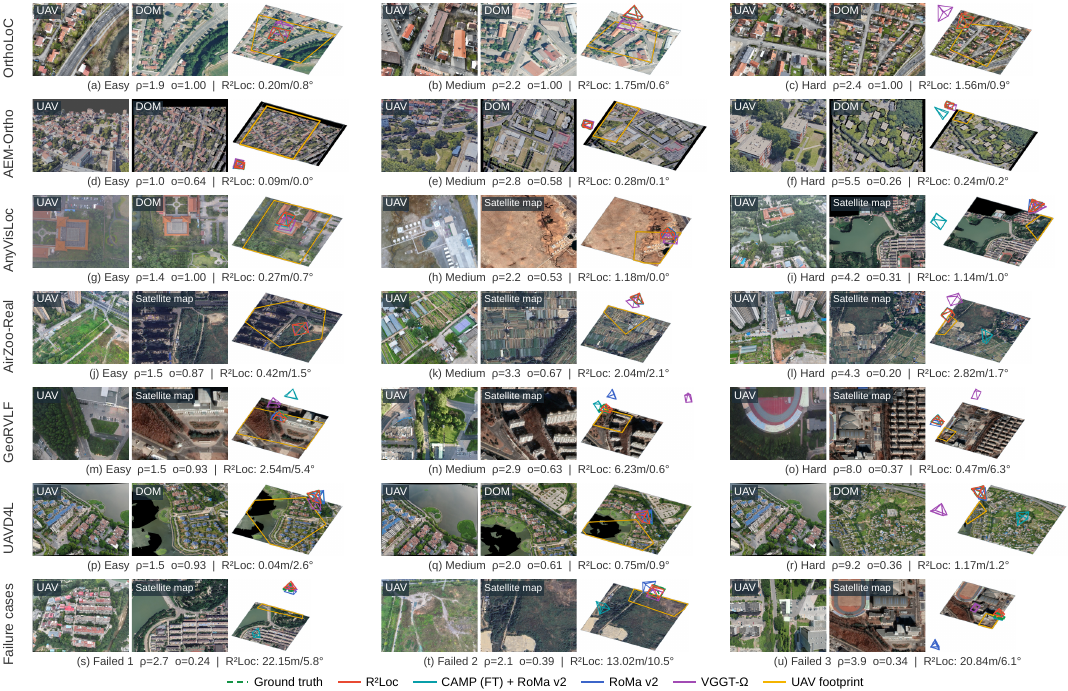}
\caption{Qualitative localization examples.
Rows show OrthoLoC, AEM-Ortho, AnyVisLoc, AirZoo-Real,
GeoRVLF, UAVD4L, and failure cases from top to bottom.
Each panel presents the UAV image, its DOM or satellite-map
reference, and a 3D camera-frustum comparison from left to right.
Gold outlines show the portion of the UAV footprint inside
the reference map, and GT frusta are dashed.
Within each panel, all frusta use the same display-only height.
Panels (s)--(u) show finite \RtwoLoc{} pose estimates that fail
the joint 10\,m/10$^\circ$ success criterion.}
\label{fig:r2_pose_comparison}
\end{figure*}

\paragraph{Robustness to Pose-Prior Uncertainty.}
\label{sec:r2exp_uncertainty}
\label{sec:uncertainty_results}

Using the larger AnyVisLoc maps, we vary the
candidate reference regions to simulate different
levels of pose-prior uncertainty and localization
difficulty.
Specifically, we use the map-to-footprint area
ratio $\rho$ and footprint overlap $o$, defined
in Eqs.~\eqref{eq:area_ratio} and
\eqref{eq:overlap_ratio}, respectively.
Four bins are considered for each variable:
$[1,2)$, $[2,4)$, $[4,8)$, and $[8,16)$ for
$\rho$, and $[0.1,0.2)$, $[0.2,0.4)$,
$[0.4,0.7)$, and $[0.7,1]$ for $o$.
Their combinations yield 16 evaluation conditions.
Fig.~\ref{fig:r2_uncertainty} presents the
joint Recall at 10\,m/10$^\circ$ for each
condition, reported separately for DOM
and satellite map. Overall, Recall decreases as the candidate-map
area increases or footprint overlap decreases.
At small area ratios and high overlap,
matching-based methods achieve slightly higher
Recall than \RtwoLoc{} in some conditions.
However, direct matching shows a sharper
decline as the search area grows and overlap
decreases.
Retrieval-then-matching pipelines alleviate
this decline by narrowing the search region
before matching.
In contrast, \RtwoLoc{} maintains competitive
performance without an explicit retrieval stage.
For example, on DOM references with
$\rho\in[8,16)$ and $o\in[0.7,1]$,
\RtwoLoc{} achieves 64.6\% Recall,
compared with 60.7\% for Sample4Geo+RoMa v2.
On satellite-map references with
$\rho\in[4,8)$ and $o\in[0.1,0.2)$,
\RtwoLoc{} achieves 10.0\% Recall,
compared with 7.3\% for CAMP+RoMa v2.
Although retrieval-then-matching remains
stronger in some challenging conditions,
\RtwoLoc{} achieves the highest Recall
in 10 of the 16 conditions for each type of
reference map. These results demonstrate the competitive
performance of \RtwoLoc{} under diverse
pose-prior uncertainty conditions without
explicit retrieval, although localization
remains challenging under extremely
limited footprint overlap.

\paragraph{Zero-Shot Transfer to Real-World Datasets.}
\label{sec:r2exp_zeroshot}
\label{sec:cross_dataset}

To further evaluate the cross-dataset generalization
of \RtwoLoc{}, we conduct zero-shot experiments
on three additional real-world UAV localization
datasets: AirZoo-Real~\cite{cheng2026airzoo},
GeoRVLF~\cite{zhang2025GeoRVLF}, and
UAVD4L~\cite{Wu2023uav4l}.
None of these datasets is used for task-specific
training, fine-tuning, or checkpoint selection
of \RtwoLoc{}.
AirZoo-Real and GeoRVLF use satellite-map
references, while UAVD4L uses DOM references.
Following the 16-condition evaluation protocol
introduced in the robustness analysis,
we report results aggregated over all
evaluated conditions. As shown in Table~\ref{tab:r2_zeroshot},
\RtwoLoc{} achieves the lowest median position
and rotation errors and the highest joint Recall
at 5\,m/5$^\circ$ and 10\,m/10$^\circ$ on
AirZoo-Real and GeoRVLF.
On UAVD4L, RoMa v2 and the retrieval-then-matching
pipelines achieve higher joint Recall.
Nevertheless, \RtwoLoc{} outperforms the
remaining matching-based methods and
general-purpose feed-forward models
at the 10\,m/10$^\circ$ threshold. Notably, localization remains challenging
on AirZoo-Real and GeoRVLF, where several
matching-based methods frequently fail
to recover camera poses.
This difficulty may be partly attributed to
substantial modality and temporal differences
between UAV images and satellite reference maps.
In contrast, the same-source DOM references
in UAVD4L exhibit smaller cross-view appearance
differences, as illustrated in rows 4--6 of
Fig.~\ref{fig:r2_pose_comparison}. These results demonstrate promising zero-shot
generalization of \RtwoLoc{}, while highlighting
the challenges of localization under substantial
cross-dataset domain shifts.

\paragraph{Qualitative Localization Examples.}
\label{sec:r2exp_qualitative}
Fig.~\ref{fig:r2_pose_comparison} shows
qualitative results across six datasets.
\RtwoLoc{} produces accurate pose estimates
with both DOM and satellite-map references
across diverse viewpoints, map-to-footprint
area ratios, and footprint overlaps,
including challenging cases with large
search regions or limited overlap. Nevertheless, localization errors can still
occur when the shared region occupies only
a small fraction of the candidate map,
as illustrated in
Fig.~\ref{fig:r2_pose_comparison}(s)--(u).
In such cases, limited shared visual evidence
and large amounts of non-overlapping map
content may increase localization ambiguity.

\begin{figure}[!t]
\centering
\includegraphics[width=\linewidth]{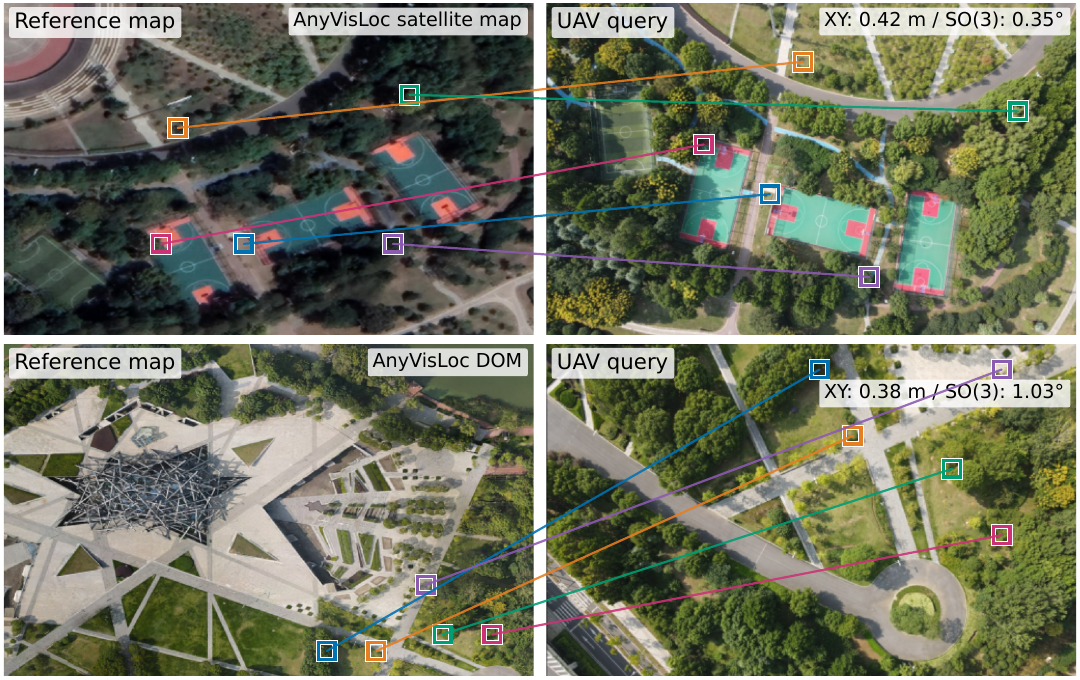}
\caption{Implicit cross-view associations in R\(^{2}\)Loc.
Each row links five UAV patches to reference-map patches with the highest attention
responses.}
\label{fig:r2_attention}
\end{figure}

\paragraph{Model Interpretability.}
\label{sec:r2exp_interpretability}
Following reloc3r~\cite{dong2025reloc3r},
we visualize the learned cross-view associations
in Fig.~\ref{fig:r2_attention}.
Specifically, we extract UAV-to-map cross-attention
responses from the first attention head of the
sixth decoder block, using the same head
for all examples.
For selected UAV patches, we visualize
the reference-map patches with the highest
attention responses, without using
ground-truth correspondences or external
feature matching. The examples show spatially meaningful
associations despite differences in scale,
viewpoint, and appearance, suggesting that
\RtwoLoc{} implicitly learns spatial
relationships between perspective UAV
images and metric rasters during direct
pose regression.

\begin{table}[!t]
\centering
\caption{Ablations on AnyVisLoc.
XY and SO(3) denote median position and rotation
errors in meters and degrees, respectively.
Rec. denotes joint Recall (\%) at 10\,m/10$^\circ$
over all evaluated query--map pairs.
E is the full model trained with the full sampling range.
Bold/underline denote the best/second
distinct displayed values.}
\label{tab:r2_ablation}
\label{tab:r2_pair_ablation}
\begingroup\setlength{\tabcolsep}{2pt}\renewcommand{\arraystretch}{1.10}\scriptsize
\begin{tabular*}{\columnwidth}{@{\extracolsep{\fill}}lrrrrrr@{}}
\toprule
 & \multicolumn{3}{c}{DOM} & \multicolumn{3}{c}{Satellite map} \\
\cmidrule(lr){2-4}\cmidrule(lr){5-7}
Variant & XY$\downarrow$ & SO(3)$\downarrow$ & Rec.$\uparrow$ & XY$\downarrow$ & SO(3)$\downarrow$ & Rec.$\uparrow$ \\
\midrule
E / Full & \textbf{10.92} & \textbf{5.97} & \textbf{47.2} & \textbf{25.13} & \underline{9.07} & \textbf{29.3} \\
A / Visual-only & 65.51 & 6.53 & 10.6 & 90.16 & 9.62 & 10.0 \\
B / Raster-only & 31.23 & 8.08 & 14.6 & 48.10 & 11.80 & 11.3 \\
C / Ray-only & 62.72 & \underline{6.25} & 13.6 & 85.76 & \textbf{8.87} & 11.1 \\
D / Direct fusion & 22.64 & 8.91 & 22.2 & 43.92 & 13.50 & 14.6 \\
F / Global scalar & 19.84 & 6.82 & 27.1 & \underline{35.53} & 10.38 & 18.4 \\
\midrule
\multicolumn{7}{@{}l}{\textit{Training pair construction (full architecture)}} \\
Narrow range & 212.57 & 37.91 & 10.5 & 244.85 & 45.48 & 8.2 \\
Moderate range & \underline{18.18} & 7.44 & \underline{34.3} & 36.75 & 11.91 & \underline{24.0} \\
\bottomrule
\end{tabular*}
\endgroup
\end{table}

\subsection{Ablation Studies}
\label{sec:r2exp_ablation}
\label{sec:ablation}

\paragraph{Raster-and-Ray Geometry.}
To examine the contributions of geometric encoding
and visual-conditioned fusion, we compare the full
model (E) with five variants.
Variant A removes both geometric encodings,
while B and C retain only raster or ray encoding.
Variant D uses direct fusion, and F replaces
visual-conditioned gates with global scalars.
All variants are trained under the same settings
and evaluated on identical AnyVisLoc evaluation pairs.
Table~\ref{tab:r2_ablation} reports median pose
errors and joint Recall at
10\,m/10$^\circ$ for DOM and satellite-map references. The full model achieves the highest joint
Recall on both reference types.
Compared with the visual-only variant,
raster-only encoding substantially reduces
position errors, while ray-only encoding
improves rotation accuracy.
These results suggest complementary roles
of metric raster coordinates and camera-ray
geometry in localization.
Combining both encodings through direct fusion
further improves joint Recall.
Moreover, the full model outperforms both
direct fusion and global-scalar fusion,
highlighting the importance of adapting
geometric contributions to local visual content.

\begin{table*}[!t]
\centering
\caption{Single-source versus mixed-source training. XY and SO(3) are all-pair median errors in meters and degrees; Rec. denotes joint Recall (\%) at 10\,m/10$^\circ$. For all methods and datasets, Recall is computed
over all evaluated query--map pairs. Bold/underline denote the best/second
distinct displayed values.}
\label{tab:r2_training_sources}
\begingroup
\scriptsize
\setlength{\tabcolsep}{2.6pt}
\renewcommand{\arraystretch}{1.15}
\resizebox{\textwidth}{!}{%
\begin{tabular}{@{}l*{15}{r}@{}}
\toprule
 & \multicolumn{3}{c}{OrthoLoC inPlace}
 & \multicolumn{3}{c}{OrthoLoC outPlace}
 & \multicolumn{3}{c}{AEM-Ortho}
 & \multicolumn{3}{c}{AnyVisLoc DOM}
 & \multicolumn{3}{c}{AnyVisLoc Satellite Map} \\
\cmidrule(lr){2-4}
\cmidrule(lr){5-7}
\cmidrule(lr){8-10}
\cmidrule(lr){11-13}
\cmidrule(lr){14-16}
Training source
 & XY$\downarrow$ & SO(3)$\downarrow$ & Rec.$\uparrow$
 & XY$\downarrow$ & SO(3)$\downarrow$ & Rec.$\uparrow$
 & XY$\downarrow$ & SO(3)$\downarrow$ & Rec.$\uparrow$
 & XY$\downarrow$ & SO(3)$\downarrow$ & Rec.$\uparrow$
 & XY$\downarrow$ & SO(3)$\downarrow$ & Rec.$\uparrow$ \\
\midrule
Mixed-source
 & \underline{1.15} & \underline{0.82} & \textbf{100.0}
 & \textbf{2.85} & \textbf{1.34} & \underline{88.8}
 & \underline{4.32} & \underline{1.03} & \underline{77.7}
 & \textbf{10.92} & \underline{5.97} & \textbf{47.2}
 & \textbf{25.13} & \underline{9.07} & \textbf{29.3} \\
\midrule
AnyVisLoc only
 & 5.40 & 2.96 & \underline{81.8}
 & 4.97 & 3.49 & 80.5
 & 71.15 & 8.33 & 4.6
 & \underline{14.54} & \textbf{5.64} & \underline{37.2}
 & \underline{30.41} & \textbf{8.65} & \underline{24.8} \\
OrthoLoC only
 & \textbf{0.72} & \textbf{0.58} & \textbf{100.0}
 & \underline{3.34} & \underline{1.41} & \textbf{90.2}
 & 307.76 & 92.97 & 0.1
 & 196.66 & 42.27 & 6.1
 & 239.52 & 51.01 & 4.5 \\
AEM-Ortho only
 & 339.95 & 92.57 & 0.0
 & 364.85 & 94.56 & 0.0
 & \textbf{1.45} & \textbf{0.77} & \textbf{90.2}
 & 442.75 & 98.43 & 0.0
 & 471.82 & 99.11 & 0.0 \\
\bottomrule
\end{tabular}}
\endgroup
\end{table*}

\begin{figure}[!t]
\centering
\includegraphics[width=\linewidth]{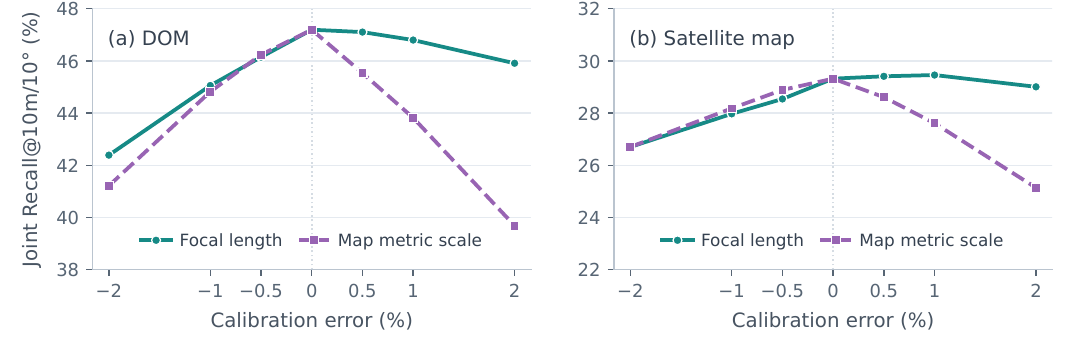}
\caption{Calibration sensitivity of \RtwoLoc{} on AnyVisLoc. Curves report joint Recall@10\,m/10$^\circ$
(\%) under separate focal-length and map-scale perturbations,
with a shared zero-error baseline.}
\label{fig:r2_calibration}
\end{figure}

\paragraph{Training Pair Construction Strategy.}
To assess the proposed pose-prior
uncertainty-aware pair construction,
we vary the training ranges of map-to-footprint
area ratio $\rho$ and footprint overlap $o$,
while keeping the architecture and training
budget fixed.
The narrow, moderate, and full settings sample from
$[1,2)\times[0.7,1]$,
$[1,4)\times[0.4,1]$, and
$[1,16]\times[0.1,1]$, respectively.
All settings are evaluated on identical AnyVisLoc pairs. As shown in Table~\ref{tab:r2_ablation},
narrow-range training performs poorly
on both reference types.
Expanding the sampling range substantially
improves localization accuracy and Recall,
with the full setting achieving the best
overall results.
This indicates that exposing the model
to diverse candidate-map extents and
footprint overlaps during training
improves its robustness to uncertain
coarse pose priors.

\paragraph{Training Sources.} To investigate the benefits of training on heterogeneous datasets, we compare mixed-source training with models trained separately on AnyVisLoc, OrthoLoC, and AEM-Ortho. The architecture and total training budget are kept fixed, and all models are evaluated on identical test pairs. As shown in Table~\ref{tab:r2_training_sources},
mixed-source training provides more balanced
performance across the evaluated datasets.
In particular, it improves joint Recall
on both AnyVisLoc reference types compared
with AnyVisLoc-only training.
Although single-source models can achieve
higher accuracy on their respective domains,
they often suffer substantial performance
degradation when transferred to other datasets.
These results highlight the benefits of
heterogeneous training for building a single
UAV-to-map localization model applicable
across diverse domains.

\paragraph{Calibration Sensitivity.}
Since raster-and-ray geometry relies on
camera intrinsics and the metric scale
of reference maps, we examine the
sensitivity of \RtwoLoc{} to calibration errors.
We independently perturb the focal lengths
$(f_x,f_y)$ and the map's meters-per-pixel
scale by a factor of $1+\delta$, where
$\delta\in\{-2,-1,-0.5,0,0.5,1,2\}\%$,
while keeping all other settings unchanged.
The experiments use identical AnyVisLoc evaluation pairs. As shown in Fig.~\ref{fig:r2_calibration},
\RtwoLoc{} exhibits relatively small Recall
reductions under perturbations within $\pm0.5\%$,
with a maximum drop of 1.7 percentage points
across the two reference types.
Larger errors cause more noticeable degradation:
at $\pm2\%$, map-scale perturbations reduce
Recall by up to 7.5/4.2 percentage points on
DOM/satellite maps, compared with 4.8/2.6
percentage points for focal-length perturbations.
These results indicate that \RtwoLoc{} tolerates
small calibration inaccuracies, but remains more
sensitive to map-scale errors in this range;
reliable metric localization still requires
reasonably accurate camera and map calibration.

%% file: sec/5_conclusion.tex
\section{Discussion and Limitations}
\label{sec:limitations}

\paragraph{Extreme Localization Conditions.}
Although \RtwoLoc{} achieves competitive performance
across a wide range of candidate-map extents and
footprint overlaps, localization remains challenging
when the shared region occupies only a small fraction
of the candidate map.
As shown in Sec.~\ref{sec:r2exp_uncertainty},
retrieval-then-matching pipelines can achieve higher
Recall in some of these conditions, but at a higher
computational cost.
The performance of \RtwoLoc{} beyond the evaluated
range, such as $\rho\gg16$ or $o<0.1$,
remains to be explored.
Future work could investigate higher-resolution
reference-map inputs to preserve finer spatial
details and broader training conditions to further
improve robustness while maintaining efficient
inference.

\paragraph{Diversity of Observation Conditions.}
\RtwoLoc{} demonstrates encouraging performance
across diverse scenes, reference modalities,
and oblique viewpoints.
However, the current evaluation data mainly cover
camera heights below 300\,m above ground level,
with optical-axis depression angles ranging from
approximately $10^\circ$ to $90^\circ$.
Its performance under high-altitude and
near-horizontal viewing conditions requires
further evaluation, as accurately pose-annotated
data under these conditions remain scarce.
Future work will explore more diverse real and
synthetic data covering a wider range of flight
heights, viewing angles, and camera fields of view.

\paragraph{Single-Frame Localization.}
\RtwoLoc{} enables efficient pose estimation
from individual UAV images.
Recent advances in multi-view visual geometry
estimation~\cite{wang2025vggt,yang2025fast3r,
wang2026pi3} and continuous UAV
localization~\cite{dhaouadi2026orthotrack, zeng2026satfix}
motivate extending \RtwoLoc{} to multiple
UAV observations.
Joint reasoning across consecutive frames
could exploit complementary visual evidence,
while inter-frame geometric constraints could
provide additional training supervision.
This extension could further support efficient
and continuous UAV-to-map localization.

\section{Conclusion}

We presented \RtwoLoc{}, a feed-forward
metric UAV-to-map localization framework
that explicitly models the asymmetric
geometry of reference maps and perspective
cameras.
By integrating metric raster and camera-ray
encodings through visual-conditioned gates,
\RtwoLoc{} directly estimates horizontal position
and full 3D orientation without requiring
additional 3D scene geometry at inference.
A pose-prior uncertainty-aware pair construction
strategy further improves robustness to varying
candidate-map extents and footprint overlaps.
Extensive experiments across six datasets
demonstrate competitive localization accuracy,
efficient inference, robustness to uncertain
pose priors, and promising zero-shot generalization.
These results establish \RtwoLoc{} as an effective
feed-forward alternative to conventional
multi-stage UAV-to-map localization pipelines.

% \section{Conclusion}

% We presented \RtwoLoc{}, a feed-forward
% metric UAV-to-map localization framework
% that explicitly models the asymmetric
% geometry of reference maps and perspective
% cameras.
% Metric raster and camera-ray encodings,
% integrated through visual-conditioned gates,
% enable direct estimation of horizontal
% position and full 3D orientation without
% requiring additional 3D scene geometry
% at inference.
% Extensive experiments demonstrate competitive
% localization accuracy, efficient inference,
% robustness to uncertain pose priors, and
% promising zero-shot generalization. Nevertheless, localization remains challenging
% under extremely limited footprint overlap
% and substantial cross-view appearance differences.
% Future work will explore more diverse training
% data and improved geometric reasoning to
% further enhance localization robustness
% under challenging observation conditions,
% particularly for narrow-field-of-view,
% near-horizontal, and high-altitude imagery.

%% file: sec/7_appendix_revised.tex
{\appendices
% Additional reproducibility details; all settings follow the measured runs.
\section{Model and Footprint Implementation}
\label{sec:supp_model}

\paragraph{Network Components}
\RtwoLoc{} builds on the two-view transformer
backbone of reloc3r~\cite{dong2025reloc3r}.
Each $512\times384$ image is divided into
$16\times16$ patches, forming a $32\times24$
token grid.
Both images are processed by a shared frozen encoder
with 24 blocks, 1024-dimensional features,
and 16 attention heads.
The encoded features are projected to 768 dimensions
before incorporating Raster-and-Ray geometry.
A shared 12-block decoder with 12 attention heads
then exchanges information between the two views.
The backbone retains its original 2D rotary positional
encoding and an MLP expansion ratio of four.

For each reference-map token, a
$2\rightarrow768\rightarrow768$ MLP with GELU
maps its local metric coordinates to a geometry feature.
This feature is multiplied by a learned residual scale
initialized to $0.01$.
The UAV geometry feature is computed from the camera
intrinsics and patch-center coordinates as detailed below.
Both branches use the visual-conditioned fusion
in Eqs.~\eqref{eq:geometry_gate} and~\eqref{eq:geometry_fusion}.
Each gate consists of a non-affine LayerNorm,
a $768\rightarrow1$ linear layer, and a sigmoid activation.
It produces one scalar per token to control the geometric
contribution across all channels.
The two branches have separate gate parameters.
Their linear weights and biases are initialized to zero,
giving an initial gate value of $0.5$.

The pose head projects each UAV-image token from
768 to 1024 dimensions and arranges the tokens
on their spatial grid.
Two residual blocks process these features.
Each block contains three $1\times1$ convolutions
with ReLU activations.
Global average pooling combines the spatial features
into one vector, which is processed by a
$1024\rightarrow1024\rightarrow1024$ MLP with ReLU.
Two linear heads then output the 2D metric
position and a 9D rotation representation,
respectively.
The latter is converted to a valid rotation
using Eq.~\eqref{eq:svd_rotation}.
% The position layer outputs the horizontal coordinates
% $(\hat{x},\hat{y})$ in meters relative to the reference-map
% center, along the raster column and row directions.
% The rotation layer outputs nine values, which are reshaped
% into a $3\times3$ matrix and converted to a valid rotation
% using Eq.~\eqref{eq:svd_rotation}.

\paragraph{Camera-Ray Encoding}
The camera encoding represents the viewing ray through
the center of each UAV image patch.
For a patch at row $r$ and column $c$ in the token grid,
using zero-based indices, its pixel center is
$(u,v)=(16(c+\tfrac12),16(r+\tfrac12))$.
The processed camera intrinsics give the scaled ray
coordinates $x=\lambda(u-c_x)/f_x$ and
$y=\lambda(v-c_y)/f_y$.

We set $D=768$ to match the decoder feature dimension
and follow the fixed frequency layout of
MaRePo~\cite{chen2024map}.
The coordinate scale is set to $\lambda=200$.
With $\omega_k=10000^{-4k/D}$ for
$k=0,\ldots,D/4-1$, the encoding is
\begin{equation}
\begin{aligned}
(g^q_{4k},g^q_{4k+1})
&=(\sin(\omega_k x),\cos(\omega_k x)),\\
(g^q_{4k+2},g^q_{4k+3})
&=(\sin(\omega_k y),\cos(\omega_k y)).
\end{aligned}
\label{eq:supp_camera_encoding}
\end{equation}

\paragraph{UAV Footprint Estimation}
\label{sec:supp_footprint}
UAV footprints are used only offline for training
and evaluation pair construction, as well as
condition labeling.
They are not required by \RtwoLoc{} at inference.
Under the horizontal-plane assumption, we project the
four image corners using Eq.~\eqref{eq:footprint_projection}.
Their horizontal intersection coordinates define the footprint.
This polygon is used when all intersections lie in front
of the camera and every corner ray points at least
$5^\circ$ below the horizon.

Otherwise, we use a local affine approximation
of ground projection.
For intrinsic-normalized image coordinates
$\boldsymbol{\nu}=[(u-c_x)/f_x,\,(v-c_y)/f_y]^\top$,
the approximation is
\begin{equation}
\mathbf X_{xy}^{\mathrm{aff}}(\boldsymbol{\nu})
=
\mathbf x_0+\mathbf L\boldsymbol{\nu},
\label{eq:supp_affine_support}
\end{equation}
where $\mathbf x_0$ is the ground intersection
of the principal viewing ray.
The two columns of $\mathbf L$ describe the horizontal
displacements caused by changes in the normalized
image coordinates.
For example, with zero camera roll,
\begin{equation}
\mathbf L
=
\begin{bmatrix}
h\sec\theta\,\mathbf r &
-h\sec^2\theta\,\mathbf f
\end{bmatrix},
\label{eq:supp_affine_scale}
\end{equation}
where $h$ is the camera height above the plane,
$\theta$ is the tilt from nadir, and
$\mathbf r,\mathbf f\in\mathbb R^2$ are the horizontal
right and forward unit directions.
The factors $h\sec\theta$ and $h\sec^2\theta$
capture the different ground-projection scales
along the two image directions.

Applying the affine mapping to the four image corners
produces a parallelogram with locally constant scale.
The resulting region provides finite sampling support
rather than exact physical ground coverage.
% The resulting region provides finite sampling support
% rather than complete physical ground coverage,
% while leaving the query image unchanged.
\section{Dataset Construction}
\label{sec:supp_data}

\paragraph{AnyVisLoc and OrthoLoC}
For AnyVisLoc, the training scenes are
01, 02, 03, 04, 05, 07, 11, 12, 14, 15,
18, 19, 21, 22, 23, 24.
The validation scenes are 09, 10, 13, 20,
and the test scenes are 06, 08, 16, 17.
These splits contain 14,928, 2,135, and 3,014
unique query images, respectively, before
candidate-map sampling. For OrthoLoC, we follow the official data splits
and retain the original query--DOM pairs for
comparative evaluation.
The \textit{inPlace} and \textit{outPlace}
test splits contain 176 and 1,415 pairs,
respectively.

\paragraph{AEM-Ortho Orthorectification and Splits}

We construct AEM-Ortho from the released
AerialExtreMatch training set~\cite{wu2026aerialextrematch},
retaining its positive-overlap pairs with nadir
references acquired at a nominal height of 500\,m.
The nadir image is orthorectified into a DOM,
while the paired oblique image serves as the UAV query.

For a reference pixel with homogeneous coordinates
$\widetilde{\mathbf u}$ and camera-axis depth $d_r$,
its world coordinates are
\begin{equation}
\mathbf X_w
=
\mathbf R_r^\top
\left(d_r\mathbf K_r^{-1}\widetilde{\mathbf u}
-\mathbf t_r\right),
\label{eq:supp_aem_unproject}
\end{equation}
where $\mathbf K_r$ denotes the reference intrinsics
and $(\mathbf R_r,\mathbf t_r)$ transforms world
coordinates to the reference camera frame.
Let $\mathbf C_r=-\mathbf R_r^\top\mathbf t_r$
be the reference camera center.
Let $\mathbf b_u,\mathbf b_v\in\mathbb R^3$
denote the horizontal unit vectors aligned
with the column and row directions of the
nadir reference image, respectively.
The orthographic raster coordinates are
\begin{equation}
\begin{bmatrix}u_o\\v_o\end{bmatrix}
=
\begin{bmatrix}c_{x,r}\\c_{y,r}\end{bmatrix}
+
\frac{1}{g}
\begin{bmatrix}
\mathbf b_u^\top\\
\mathbf b_v^\top
\end{bmatrix}
(\mathbf X_w-\mathbf C_r),
\label{eq:supp_aem_ortho}
\end{equation}
where $(c_{x,r},c_{y,r})$ is the reference principal point
and $g\simeq0.2222$\,m/pixel is the fixed ground
sampling distance.
\begin{figure}[!h]
    \centering
    \includegraphics[width=\linewidth]
    {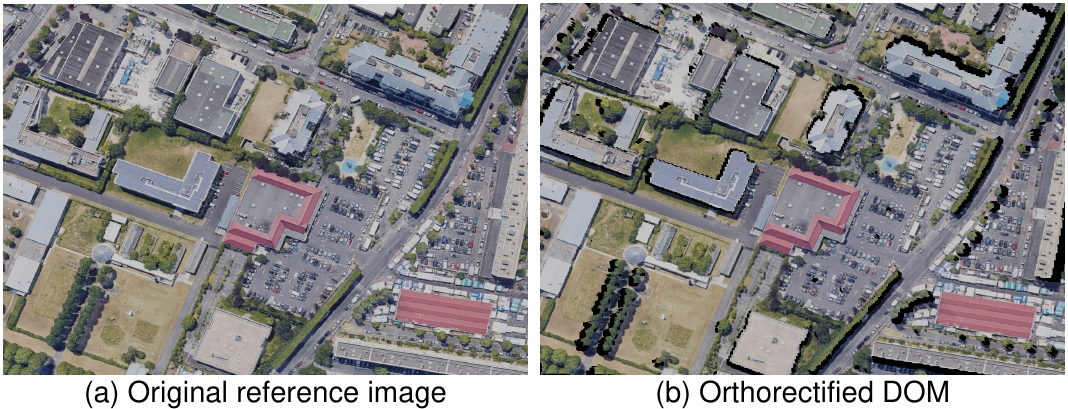}
    \caption{AEM-Ortho reference construction example.}
    \label{fig:aem_orthorectification}
\end{figure}

We construct a surface mesh from the reference depth,
excluding triangles that cross depth discontinuities.
The mesh is then rasterized onto an orthographic grid,
with visibility used to resolve overlapping surfaces
and source RGB values sampled to generate the DOM.
Figure~\ref{fig:aem_orthorectification} shows an example
of this process. We adopt a geographically disjoint split.
The training regions include Berlin, Luzern,
Madrid, Milano, NewYork, Tokyo, and Torino;
the validation regions include Basel, Bern,
German, and Rivas; and the test regions include
Paris, Rouen, and UK.
The resulting splits contain 43, 9, and 10 scenes,
respectively. 

\paragraph{Zero-Shot Evaluation Datasets}
For AirZoo-Real, camera intrinsics and orientations
are derived from image metadata.
For GeoRVLF, we use GPS positions and derive camera
orientations from drone yaw and gimbal pitch,
assuming zero roll. For UAVD4L, we use the official pose annotations
of its wide-angle camera.

\section{Baseline Adaptation Details}
\label{sec:supp_baselines}
% Declare the wide table early so it shares a page with its discussion.
% \input{sec/supp_dsm_table}
\paragraph{Retrieval Model Fine-Tuning}
Each retriever is initialized from its public checkpoint
and fine-tuned on the same source training splits
as \RtwoLoc{}.
For each training query, we generate tiles within
its candidate map using the footprint-based tile size
and half-tile strides described in the main paper.
A UAV image and a tile form a positive pair when
the tile covers at least 50\% of the query's full
training footprint.
Queries without a qualifying tile are excluded
from retrieval fine-tuning. To reduce false negatives, samples from spatially
overlapping source regions are masked when constructing
negative pairs.
We retain each method's original training objective
and adapt its classification heads where required.
Fine-tuning runs for up to 30 epochs.
The checkpoint is selected by the geometric coverage
of the top-ranked tiles on the held-out source
validation split.
No target-test data are used for fine-tuning
or checkpoint selection.

\paragraph{Bearing-UAV Fine-Tuning}

We initialize Bearing-UAV from its publicly released
cross-view checkpoint and fine-tune it on the same
source training and validation splits as \RtwoLoc{}.
To match its input structure, each reference map
is divided into four non-overlapping quadrants,
ordered as top-left, top-right, bottom-left,
and bottom-right.
The four quadrants and the UAV image are resized
to $256\times256$, forming a five-image input sample.
The position target is defined relative to the
complete reference map rather than individual quadrants. We retain the original weighted Smooth L1 loss
and fine-tune the model for 100 epochs using Adam,
with an initial learning rate of $10^{-5}$
and a global batch size of 16.
The sampling weights for AnyVisLoc DOM,
AnyVisLoc satellite map, OrthoLoC, and AEM-Ortho
are $1/6$, $1/6$, $1/3$, and $1/3$, respectively.
The checkpoint with the lowest validation
loss is selected for evaluation.
\paragraph{\texorpdfstring
{VGGT and VGGT-$\Omega$ Metric Registration}
{VGGT and VGGT-Omega Metric Registration}}

VGGT and VGGT-$\Omega$ predict geometry in a model-defined
frame with unknown metric scale. To recover metric camera
poses, we register their reference-view geometry to the
georeferenced map. Reference points $\hat{\mathbf X}_i$
are taken directly from the point head of VGGT and, for
VGGT-$\Omega$, obtained by backprojecting predicted depth
with the predicted camera parameters. The corresponding
reference pixels are converted by raster georeferencing
into metric points $\mathbf Y_i$ on the reference plane.
We then estimate a similarity transform
\begin{equation}
(s,\mathbf A,\mathbf b)
=
\underset{
s>0,\;\mathbf A\in\mathrm{SO}(3),\;\mathbf b\in\mathbb R^3
}{\arg\min}
\sum_{i\in\mathcal I}
\left\|
s\mathbf A\hat{\mathbf X}_i+\mathbf b-\mathbf Y_i
\right\|_2^2,
\label{eq:supp_sim3}
\end{equation}
where $s$, $\mathbf A$, and $\mathbf b$ denote the scale,
rotation, and translation from the predicted frame to the
metric map frame. The correspondence set $\mathcal I$ is
sampled on a fixed reference grid and filtered by the
median prediction confidence. An SVD-based fit enforces a
positive scale and a proper rotation, followed by three
refinement rounds that retain the 80\% of correspondences
with the smallest registration residuals.

The estimated transform maps the predicted query camera
center and orientation into the metric map frame:
\begin{equation}
\begin{aligned}
\hat{\mathbf C}_m
&=
s\mathbf A
\left(-\hat{\mathbf R}_q^\top\hat{\mathbf t}_q\right)
+\mathbf b,\\
\hat{\mathbf R}_{m\to q}
&=
\hat{\mathbf R}_q\mathbf A^\top,
\end{aligned}
\label{eq:supp_camera_transport}
\end{equation}
where $\hat{\mathbf R}_q,\hat{\mathbf t}_q$ are the
predicted camera extrinsics. Registration
uses only reference-view geometry and raster
georeferencing, without query ground-truth position or
orientation.
}